\documentclass[conference]{IEEEtran}
\IEEEoverridecommandlockouts

\usepackage{cite}
\usepackage{amsmath,amssymb,amsfonts}
\usepackage{algorithmic}
\usepackage{graphicx}
\usepackage{textcomp}
\usepackage{xcolor}
\usepackage{booktabs}
\usepackage{multirow}
\usepackage{url}

\makeatletter
\def\@IEEEsectpunct{.\ }
\makeatother

\begin{document}

\title{Mobilizing Patient Outcome Analysis by Small Language Models}

\author{
\IEEEauthorblockN{
Ibra Niang\IEEEauthorrefmark{1},
Yu Wu\IEEEauthorrefmark{2},
Franck Dernoncourt\IEEEauthorrefmark{3},
Ryan A. Rossi\IEEEauthorrefmark{3},\\
I-Chan Huang\IEEEauthorrefmark{4},
Qiunan Zhang\IEEEauthorrefmark{5},
Xiaolei Huang\IEEEauthorrefmark{2}
}
\IEEEauthorblockA{
\IEEEauthorrefmark{1}University of Memphis, Memphis, TN, USA\\
\IEEEauthorrefmark{2}University of Missouri, Columbia, MO, USA\\
\IEEEauthorrefmark{3}Adobe Research, USA\\
\IEEEauthorrefmark{4}St. Jude Children's Research Hospital, Memphis, TN, USA\\
\IEEEauthorrefmark{5}Alabama State University, Montgomery, AL, USA
}
\thanks{Corresponding author: Xiaolei Huang 
(xiaolei.huang@missouri.edu).}
}

\maketitle

\begin{abstract}
Small language models (SLMs) offer a promising foundation for privacy-preserving and resource-efficient mobile health systems, but processing lengthy clinical records can still impose substantial memory, latency, and energy costs. 
We develop and evaluate an efficient clinical inference pipeline that reduces the amount of patient-note context while preserving information relevant to patient outcomes.
We compare full-note processing, position-based head--tail truncation, and task-aware clinical evidence selection for mortality, 30-day readmission, and ICU length-of-stay predictions. 
The system leverages three 4B SLMs under zero-shot prompting, in-context demonstrations, and supervised fine-tuning and jointly measures predictive performance, retained context, end-to-end inference latency, throughput, peak memory, and GPU energy. 
Our task-aware selection reduces note context by 63--91\%, substantially reduces peak inference memory, and improves performance in general, while the improvements vary across tasks and adaptations. 
Our system-level evaluation also shows that context reduction alone does not guarantee efficient deployment: lightweight lexical selection can reduce inference cost, whereas semantic selection overhead can outweigh the savings from processing fewer tokens. 
Comparisons with 27B--32B models further show that increased model scale does not consistently improve outcome performance under matched adaptation settings. 
These findings identify context allocation and selection overhead as important systems-level design considerations for deploying SLM-based clinical decision-support workloads on resource-constrained health platforms.\footnote{Our code will be available at \url{https://github.com/trust-nlp/SLM4MobileHealth}.}
\end{abstract}

\begin{IEEEkeywords}
patient outcome predictions, small language model, AI efficiency, mobile health systems
\end{IEEEkeywords}

\section{Introduction}\label{intro}
\begin{figure*}[t]
\centering
\includegraphics[width=\textwidth]{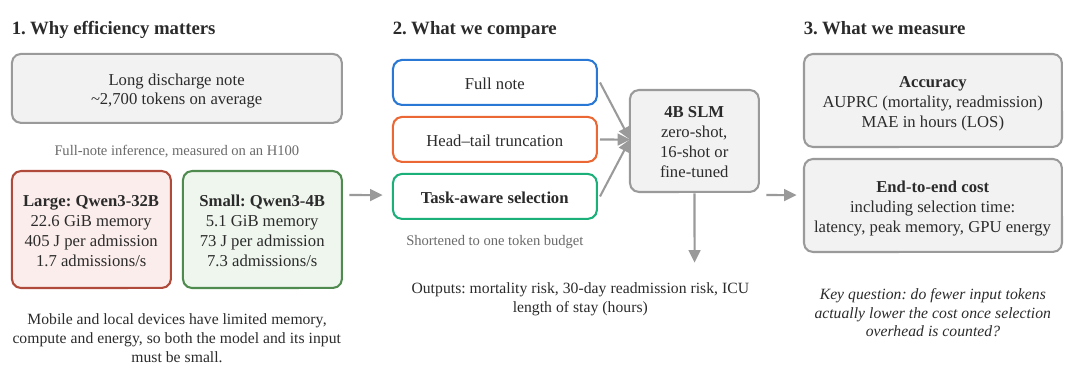}
\caption{Overview of the study. Long discharge notes and larger models raise memory and energy costs (left; full-note Qwen3 measurements on one H100). We compare three input policies for small language models under three adaptation regimes (middle) and evaluate both accuracy and end-to-end cost, including the time spent selecting text (right).}
\label{fig:overview}
\end{figure*}

Clinical language models are critical analysis modules in mobile health systems for patient outcomes such as hospital readmission, mortality, and length of stay. 
Previous work has shown that clinical notes can provide a substantial predictive signal. ClinicalBERT~\cite{huang2019clinicalbert} used clinical notes for readmission prediction, GatorTron~\cite{yang2022gatortron} scaled clinical language representations, and NYUTron~\cite{jiang2023nyutron} demonstrated outcome prediction directly from health-system notes. 
More recent benchmarks have extended this setting to prompted and fine-tuned language models~\cite{zhu2026clinicrealm}. 
However, these studies mainly focused on improving or comparing prediction models, and gave less attention to a particularly important question for small language models (SLMs), namely \emph{how much of a long clinical note does the model actually need to read?} 
Discharge summaries provide a useful setting for studying this question. 
They contain information distributed across diagnoses, procedures, hospital course, medications, complications, and discharge planning, but are often substantially longer than the amount of text needed to express the final prediction. 
In our MIMIC-IV cohort, a discharge summary contains approximately 2,700 model tokens on average, and one quarter exceed 3,300 tokens, while the required model output is only a probability or a numerical estimate. 
Passing the entire note therefore increases input processing cost and may expose the model to information that is weakly related to the target. 
Simple truncation reduces the cost but may discard clinically important evidence in the process. 
Even models with sufficiently long context windows do not necessarily use information uniformly across the input~\cite{liu2024lost}.
Context and prompt compression offer another possibility. 
General-domain methods have shown that long inputs can often be shortened while preserving task performance~\cite{li2023selective, jiang2023llmlingua, jiang2024longllmlingua, pan2024llmlingua2}. 
However, clinical outcome analysis differs from tasks such as question answering, where relevant evidence may be concentrated in a small number of passages. 
Evidence related to mortality, readmission, or ICU length of stay can occur throughout a discharge summary and can vary substantially by outcome. 
Moreover, selecting relevant text is not computationally free.
A more sophisticated selection procedure may reduce the workload of the prediction model while introducing its own preprocessing overhead. 
Evaluating compression for SLM-based clinical analysis therefore requires considering both \emph{which information is retained} and the \emph{end-to-end cost of obtaining it}.

In this work, we systematically study this accuracy-efficiency trade-off and develop our efficient method to promote SLM deployment for mobile health systems. 
We consider three input policies: the complete discharge summary, conventional head--tail truncation, and task-aware sentence selection. 
The task-aware strategy ranks sentences according to their relevance to a predefined vocabulary for each outcome, retains the highest-ranked sentences within a token budget, and restores their original order. 
Mortality uses sentence-embedding similarity, while readmission and length of stay use lexical relevance scoring. 
The approach validates if allocating a limited input budget to task-relevant clinical text is preferable to reading the full note or selecting text based only on its position.
We evaluate these input policies on 65,330 MIMIC-IV admissions for three retrospectively defined outcomes: in-hospital mortality, observed 30-day readmission, and the length of the final ICU stay. Experiments use three 4B-parameter instruction models: Gemma-3-4B-IT, Qwen3-4B, and MedGemma-4B-IT. 
We examine whether the effect of context selection changes as the model receives increasing task adaptation, from zero-shot prompting to in-context demonstrations and supervised fine-tuning. 
We additionally measure input reduction and selection overhead, use random-selection and simple predictive controls to distinguish relevance from compression alone, and compare against larger models from the same families to examine the interaction between context allocation and model scale. 
Our study is organized around four research questions:
\paragraph{RQ1: Input selection} 
How does task-aware context selection compare with full-note input and conventional head--tail truncation for clinical outcome analysis using SLMs?

\paragraph{RQ2: Adaptation regime} 
Does the effect of context selection change across zero-shot prompting, in-context demonstrations, and supervised fine-tuning?

\paragraph{RQ3: Accuracy--efficiency trade-off} 
How much input-processing cost can be reduced through context selection, and what predictive performance is retained after accounting for the cost of selection itself?

\paragraph{RQ4: Model scale} 
Can smaller models remain competitive with larger models under matched adaptation and input policies?

Following these research questions, our benchmark evaluate clinical inference configurations across different context allocation strategies, model adaptation regimes, and model scales.
We analyze how performance varies across prompting, in-context demonstrations, and supervised fine-tuning, and across model scale.
An efficiency evaluation explicitly accounts for the overhead introduced by text selection rather than equating token reduction with end-to-end efficiency.
Results show that our task-aware selection improves mortality performance relative to simple head--tail truncation across 4B SLMs, and retaining additional context increases for some tasks after supervised fine-tuning.
These findings indicate that context selection, task characteristics, and model adaptation should be considered jointly when deploying SLMs for efficient mobile health systems.

\section{Data and Tasks}
\label{data}
We use discharge summaries from MIMIC-IV-Note v2.2~\cite{johnson2023mimicivnote} to evaluate our inference pipeline on three patient outcome tasks: in-hospital mortality, 30-day readmission, and length of stay (LOS).
In-hospital mortality is a binary admission outcome, 30-day readmission indicates whether another admission is recorded within 30 days after discharge, and LOS is the duration in hours of the admission's final ICU stay.
We link each discharge summary to the patient, admission, and ICU-stay records in MIMIC-IV v2.2~\cite{johnson2023mimiciv}, which provide the outcome labels and patient information for care at the Beth Israel Deaconess Medical Center.
We retained adult hospital admissions with at least one ICU stay and a discharge summary, including repeat admissions.
Of 431,231 hospital admissions, 66,239 included an ICU stay and 65,330 also had a discharge summary, from a total of 50,253 patients.
We lowercased the notes, removed de-identification placeholders and boilerplate, and normalized whitespace.
We also replaced every sentence or line that states an outcome explicitly, such as death, readmission, length of stay, or discharge disposition, with \texttt{[TARGET\_INFORMATION\_REMOVED]}.
This masking affected 98.9\% of notes, mainly because discharge disposition appears in almost every summary (64,071 notes).
Because mortality and LOS are already known when the discharge summary is written, these tasks estimate outcomes retrospectively rather than predict prospective risk.

\begin{table}[htp]
\caption{Cohort characteristics of the 65,330 admissions. Note lengths use the Gemma-3-4B-IT tokenizer.}\label{tab:cohort}
\centering
\begin{tabular}{@{}lr@{}}
\toprule
Characteristic & Value \\
\midrule
Patients / admissions & 50,253 / 65,330 \\
Age, mean (SD); median [IQR], y & 63.6 (17.2); 65 [53--77] \\
Female, n (\%) & 22,205 (44.2) \\
\addlinespace
\multicolumn{2}{@{}l}{Note length, tokens} \\
\quad Mean & 2,683 \\
\quad 25th percentile & 1,848 \\
\quad Median (50th percentile) & 2,514 \\
\quad 75th percentile & 3,312 \\
\quad Minimum / maximum & 25 / 12,383 \\
\addlinespace
\multicolumn{2}{@{}l}{Outcomes, per admission} \\
\quad In-hospital mortality, n (\%) & 6,665 (10.2) \\
\quad 30-day readmission, n (\%) & 12,150 (18.6) \\
\quad ICU LOS, median [IQR], h & 46.0 [26.1--87.4] \\
\quad ICU LOS, mean (SD), h & 81.8 (116.8) \\
\bottomrule
\end{tabular}
\end{table}

Table~\ref{tab:cohort} summarizes the cohort and data statistics.
Outcome labels are imbalanced: mortality occurs in 10.2\% of admissions and readmission in 18.6\%, and LOS is strongly right-skewed (mean 81.8 hours, median 46.0 hours).
The notes are much longer than the required output, which is a single probability or number of hours.
A cleaned and masked note averages 2,683 tokens with the Gemma-3-4B-IT tokenizer, and almost all notes exceed the budgets studied here: 96.5\% are longer than 1,024 tokens and 99.7\% longer than 512.
Processing long notes can increase inference latency, GPU memory use, and energy consumption per admission.
These costs are particularly relevant to mobile health and local clinical systems, where available memory, compute, and energy may all be very limited.
Shortening inputs is one direct way to lower them, but it also raises two important questions that the rest of this paper addresses: which parts should be retained for each outcome, and whether selection overhead offsets the savings from processing less text.

\section{Method}
\label{methods}

Long clinical notes impose substantial inference costs on small language models (SLMs), even though only part of a note may be relevant to a specific patient outcome.
To reduce this unnecessary context while preserving predictive evidence, we compare task-aware context selection against full-note input and conventional position-based truncation.
Our approach decomposes each discharge summary into clinical units, scores their relevance to the target outcome, and retains the highest-ranked evidence within a fixed token budget while preserving the original document order.
The selector is lightweight and requires no additional generative model, so it can be evaluated as one component of a resource-constrained inference pipeline.

\paragraph{Problem Formulation} Admission \(i\), belonging to patient \(g_i\), has note \(x_i\) and label \(y_i^{(t)}\) for task \(t\).
Let \(M\) denote cleaning and masking, and let \(C_{t,B}\) retain at most \(B\) note tokens.
A prompted prediction is
\[
\hat y_i^{(t)}=R_t\!\left[f_\theta\!\left(P_t\left(C_{t,B}(M(x_i))\right)\right)\right],
\]
where \(P_t\) constructs the task prompt, \(f_\theta\) is the frozen instruction model and \(R_t\) parses its answer.
Within each model, task, and prompting regime, only the input policy changes.
For SFT (supervised fine-tuning), each input policy receives a separately fitted adapter and scalar prediction head under the same training settings, so the comparison measures the effect of using that policy during both training and inference.

\subsection{Task-Aware Context Selection}

Task-aware selection splits each note into sentences and lines and ranks them according to their relevance to a predefined vocabulary for the target outcome.
The vocabularies cover acute instability and organ support for mortality; chronic disease, prior care use, adherence, and social support for readmission; and procedures, complications, and recovery needs for LOS.
Sentences are greedily retained until the task-specific token budget is reached, after which the selected sentences are restored to their original document order.
Selection uses no outcome labels and does not generate or rewrite the clinical text.
To distinguish relevance-based selection from the effect of sentence-preserving compression alone, we additionally use a random-chunk control.
It applies the same sentence boundaries and budget-filling procedure as task-aware selection, but randomizes the sentence ranking using three selection seeds.

\paragraph{Prediction and Adaptation} We evaluate the input policies under three levels of task adaptation: zero-shot prompting, in-context demonstrations, and supervised fine-tuning (SFT).
For prompting, the model receives the task instruction and the selected note and returns a structured answer: a probability for mortality or readmission, or an estimated number of hours for LOS.
We apply each model's chat template, disable SLMs' (e.g., Qwen) thinking mode, and decode greedily for at most 32 tokens; unparseable answers receive 0.5 for a binary outcome or the training median for LOS and remain in the evaluation.
Zero-shot prompting uses no labeled examples, whereas the 16-shot setting adds patient-disjoint demonstrations drawn only from the training set, each an eight-token masked excerpt with its label.
The data entries and instructions are fixed within each model and task, so only the query note changes between input policies.
For SFT, we use LoRA adapters~\cite{hu2022lora} with a scalar prediction head on the final representation.
Mortality and readmission are formulated as binary classification, and LOS as regression over normalized hours.
We combine different options of model size, adaptation regime, and input policy by experimental settings.

\paragraph{Efficiency Measurement} We distinguish reductions in note length from improvements in end-to-end inference efficiency.
Context selection reduces the amount of text processed by the prediction model but also introduces preprocessing overhead, particularly when semantic sentence scoring requires an additional encoder that runs on CPU.
We therefore report retained note tokens and mean inference time per admission for all three tasks and, for mortality, throughput, peak allocated GPU memory, and GPU energy per admission.
All measurements include input preparation and context selection, so they reflect the cost of obtaining the compressed input as well as processing it.
GPU energy includes idle energy while the GPU waits for input preparation and excludes CPU energy.
We include the hardware and measurement protocol in Section~\ref{setup}.

\section{Experimental Setup}
\label{setup}

We split patients 80/10/10 into training, validation and test sets using seed 42 to ensure reproducible process, stratifying on each patient's joint mortality and readmission status.
All admissions from a patient remain in one split, producing 52,219 training, 6,553 validation and 6,558 test admissions.
Mortality prevalence is approximately 10.2\% across splits, while readmission prevalence ranges from 18.2\% to 18.7\%.
We only draw demonstrations and SFT examples from training patients to ensure fair comparisons.
The validation split is used for selector development and SFT early stopping.

\paragraph{Input Policies} We compare our task-aware approach with two standard input policies with our task-aware context selection (Section~\ref{methods}).
Full-note input retains the entire masked discharge summary, while head--tail truncation~\cite{sun2019finetune} keeps 65\% of the token budget from the beginning of the note and 35\% from the end.
All policies count tokens using the receiving model's tokenizer, and notes already within the budget remain unchanged; differences between model tokenizers can therefore lead to small differences in the retained text.

\paragraph{Models and Training} The small models are Gemma-3-4B-IT~\cite{gemma2025gemma3}, Qwen3-4B~\cite{yang2025qwen3} and MedGemma-4B-IT~\cite{sellergren2025medgemma}.
The model-scale comparison adds Qwen3-32B, Gemma-3-27B-IT and MedGemma-27B-IT.
Prompting uses frozen bf16 weights.
For SFT, we use NF4 weights~\cite{dettmers2023qlora}, LoRA rank 8, alpha 16 and dropout 0.1, AdamW with learning rate \(2\times10^{-4}\), an effective batch size of 16, and at most five epochs with early-stopping patience 2.
Every SFT run uses the same 512 labeled training admissions.
A fixed supervision budget allows us to compare input policies under limited supervision while keeping labeling and training budgets consistent across models.
Hyperparameters are shared across input policies rather than tuned separately.
The small-model design comprises 81 different studies: three models, three outcomes, three inputs, and three random seeds 42, 43 and 44.
Before test scoring, each saved checkpoint must reproduce its validation predictions.

\paragraph{Evaluation Metrics and Statistics} We validate and evaluate our experiments by both performance and efficiency measurements.
We use area under the precision--recall curve (AUPRC) as the primary metric for mortality and readmission, and mean absolute error (MAE), measured in hours, as the primary metric for LOS.
AUROC and Brier score are reported as secondary metrics for the binary outcomes.
Outcome prevalence provides the chance reference for AUPRC.
Comparisons use the same admissions across input policies.
We compute paired 95\% confidence intervals using 1,000 patient-level bootstrap resamples, preserving dependence among repeated admissions from the same patient.
For SFT experiments, the standard deviation across training seeds summarizes variation due to model fitting, while bootstrap intervals summarize patient-level variation conditional on the fitted models.
For LOS, a constant baseline predicts the training-set median of 45.86 hours for every admission and achieves a test MAE of 54.97 hours.
Model-scale comparisons use the same evaluation split, adaptation regime, and input policy.

\paragraph{Hardware and Efficiency Protocol} All efficiency measurements use one NVIDIA H100 GPU, batch size one, NF4 weights, the seed-42 SFT checkpoints, and the 6,553 validation admissions, with each task's own note budget (1,024, 256 and 512 tokens for mortality, readmission and LOS).
Throughput is computed from validation wall time, and peak memory and GPU energy from inference-only replays of the same checkpoints, excluding checkpoint loading and any training or optimizer state.

\paragraph{Selector Configuration} We configure the task-aware selector using a 512-patient validation pilot with Gemma-3-4B-IT.
We compare lexical vocabulary coverage, BM25~\cite{robertson2009bm25} and cosine similarity of \texttt{all-MiniLM-L6-v2} sentence embeddings~\cite{reimers2019sbert,wang2020minilm,sentenceTransformersMiniLML6} at budgets of 256, 512, 1,024 and 2,048 tokens.
For each outcome, we retain the configurations within 0.02 AUPRC or 2 hours MAE of head--tail at the same budget and choose the one with the lowest median latency among them.
For readmission and LOS, the fastest qualifying settings use lexical scoring with budgets of 256 and 512 tokens, respectively.
For mortality, no lexical or BM25 setting satisfies the performance criterion.
Semantic sentence scoring qualifies at 1,024 and 2,048 tokens, and we select the faster 1,024-token configuration despite its cost.
These selector settings are then transferred unchanged to the other models.
The random-chunk control and additional budget sweeps are treated as validation analyses, separate from the main test comparison.

\section{Results}\label{results}

We examine four questions: whether relevance-based input selection improves outcome estimation, how adaptation changes its effect, whether shorter notes reduce inference cost once selection overhead is included, and how small models compare with larger ones.
Tables~\ref{tab:performance} and~\ref{tab:scale_validation} report test AUPRC and LOS MAE on the 6,558 held-out admissions for the small and large models. 
Task-aware selection uses budgets of 1,024, 256 and 512 tokens for mortality, readmission and LOS. 
SFT results are means over three seeds trained on 512 tokens.
Efficiency measurements use the 6,553 validation admissions.
Overall, the results show that relevance-based selection can outperform positional truncation, but its accuracy and efficiency benefits depend strongly on the task, the adaptation regime, and the cost of performing selection itself.

\begin{table*}[htp]
\caption{Test performance of the 4B models on 6,558 admissions. Mortality and readmission use AUPRC ($\uparrow$); LOS uses MAE in hours ($\downarrow$). Ours: task-aware selection; bold: best input per model and method.}\label{tab:performance}
\centering\small
\setlength{\tabcolsep}{8pt}
\begin{tabular}{@{}lllrrr@{}}
\toprule
Model & Method & Input & Mortality $\uparrow$ & Readmission $\uparrow$ & LOS (h) $\downarrow$ \\
\midrule
\multirow{3}{*}{Gemma-3-4B-IT} & \multirow{3}{*}{Zero-shot} & Full note & 0.683 & 0.186 & 56.50 \\
 &  & Head--tail & 0.637 & \textbf{0.191} & 58.65 \\
 &  & Ours & \textbf{0.741} & 0.191 & \textbf{56.28} \\
\addlinespace
\multirow{3}{*}{Qwen3-4B} & \multirow{3}{*}{Zero-shot} & Full note & \textbf{0.726} & \textbf{0.216} & 58.25 \\
 &  & Head--tail & 0.597 & 0.196 & \textbf{56.01} \\
 &  & Ours & 0.706 & 0.185 & 56.11 \\
\addlinespace
\multirow{3}{*}{MedGemma-4B-IT} & \multirow{3}{*}{Zero-shot} & Full note & 0.818 & \textbf{0.193} & 66.94 \\
 &  & Head--tail & 0.752 & 0.190 & 66.19 \\
 &  & Ours & \textbf{0.824} & 0.187 & \textbf{63.50} \\
\midrule
\multirow{3}{*}{Gemma-3-4B-IT} & \multirow{3}{*}{16-shot} & Full note & \textbf{0.495} & 0.179 & 296.07 \\
 &  & Head--tail & 0.286 & \textbf{0.190} & 102.08 \\
 &  & Ours & 0.391 & 0.180 & \textbf{82.61} \\
\addlinespace
\multirow{3}{*}{Qwen3-4B} & \multirow{3}{*}{16-shot} & Full note & \textbf{0.612} & \textbf{0.186} & \textbf{97.67} \\
 &  & Head--tail & 0.476 & 0.182 & 179.66 \\
 &  & Ours & 0.485 & 0.179 & 181.50 \\
\addlinespace
\multirow{3}{*}{MedGemma-4B-IT} & \multirow{3}{*}{16-shot} & Full note & \textbf{0.790} & \textbf{0.186} & 2548.79 \\
 &  & Head--tail & 0.715 & 0.183 & 294.37 \\
 &  & Ours & 0.680 & 0.184 & \textbf{206.97} \\
\midrule
\multirow{3}{*}{Gemma-3-4B-IT} & \multirow{3}{*}{SFT} & Full note & \textbf{0.982} & \textbf{0.237} & \textbf{57.73} \\
 &  & Head--tail & 0.981 & 0.209 & 58.88 \\
 &  & Ours & 0.963 & 0.205 & 57.79 \\
\addlinespace
\multirow{3}{*}{Qwen3-4B} & \multirow{3}{*}{SFT} & Full note & \textbf{0.980} & \textbf{0.238} & \textbf{55.15} \\
 &  & Head--tail & 0.964 & 0.212 & 59.53 \\
 &  & Ours & 0.969 & 0.197 & 57.47 \\
\addlinespace
\multirow{3}{*}{MedGemma-4B-IT} & \multirow{3}{*}{SFT} & Full note & \textbf{0.981} & \textbf{0.236} & \textbf{55.67} \\
 &  & Head--tail & 0.973 & 0.207 & 60.38 \\
 &  & Ours & 0.964 & 0.206 & 57.97 \\
\bottomrule
\end{tabular}
\end{table*}

\begin{figure*}[t]
\centering
\includegraphics[width=\textwidth]{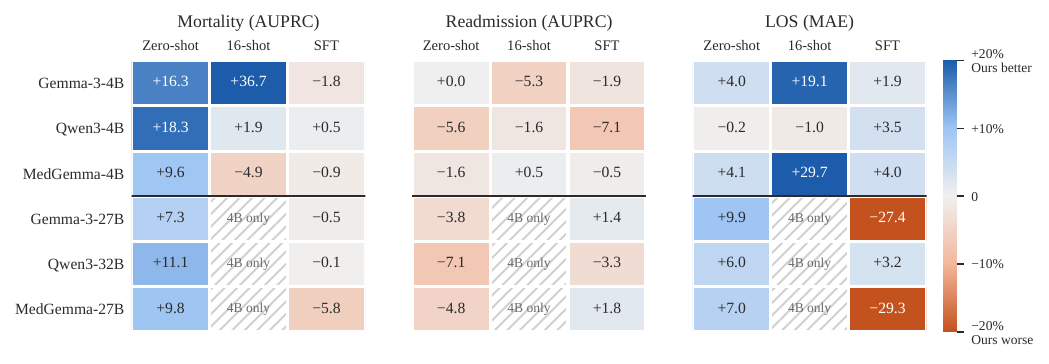}
\caption{Relative change of task-aware selection (Ours) against head--tail truncation at the same token budget on the 6,558 test admissions. Positive values (blue) mean Ours is better: higher AUPRC for mortality and readmission, lower MAE for LOS. Colours are capped at $\pm$20\%; 16-shot results are reported for the 4B models only.}
\label{fig:heatmap}
\end{figure*}

\subsection{RQ1: Does Input Selection Improve Performance?}

Fig.~\ref{fig:heatmap} answers, for every model, task and adaptation regime, how task-aware selection compares with head--tail at the same budget.
For zero-shot mortality prediction, task-aware selection consistently improves over head--tail across the three 4B models, increasing AUPRC by 0.072--0.108.
Its advantage over the full note is less consistent.
Gemma improves from 0.683 to 0.741 ($\Delta=0.058$, 95\% CI 0.032--0.086), whereas the Qwen and MedGemma intervals include zero.
Relevance-based selection therefore clearly improves over positional truncation for mortality, but does not consistently outperform retaining the full note.
The random-chunk control on validation helps separate the effects of relevance scoring from those of compression and broader note coverage.
At the same budgets, task-aware selection outperforms the mean of three random selections for every model and outcome, by 0.040--0.070 AUPRC for mortality, 0.009--0.015 AUPRC for readmission, and 0.8--4.1 hours MAE for LOS.
Random sentence selection itself also beats head--tail for mortality with Gemma and Qwen (0.710 versus 0.698 and 0.706 versus 0.649).
Thus, part of the gain over head--tail comes from drawing information throughout the note, while relevance scoring provides an additional benefit beyond random compression.
The other outcomes behave differently.
Readmission AUPRC ranges from 0.185 to 0.216 against a test prevalence of 0.182.
For Qwen, task-aware input reduces AUPRC from 0.216 to 0.185 ($\Delta=-0.030$, 95\% CI $[-0.039,-0.023]$); Gemma and MedGemma differences from full notes include zero.
For LOS, selected input reduces Qwen's error relative to full notes, but no zero-shot configuration outperforms the constant predictor: every MAE is at least 56.01 hours, against 54.97 hours for always predicting the training median.
RQ1 therefore has a task-dependent answer.
Selection helps mortality relative to truncation, but zero-shot readmission is barely above chance and zero-shot LOS is worse than a constant under every policy.

\subsection{RQ2: Does Adaptation Change the Effect of Selection?}

The tested 16-shot format performs worse than zero-shot in all 27 matched small-model outcome/input comparisons.
Mortality and readmission AUPRC decline, and LOS MAE rises to 82.61--2,548.79 hours.
These large errors are parsed numerical answers, not parsing failures, so they remain in the evaluation.
Because each demonstration contains only an eight-token excerpt, this result concerns that restricted format; it does not show that demonstrations with more clinical context would also fail.
After SFT, full notes give the highest mean mortality and readmission AUPRC for every small model.
Mortality AUPRC with full notes is 0.982 for Gemma, 0.980 for Qwen and 0.981 for MedGemma.
Task-aware input improves on head--tail for Qwen mortality, but scores lower than head--tail for both Gemma models.
Readmission AUPRC with full notes is 0.237, 0.238 and 0.236, respectively.
Both compressed policies score lower, with task-aware input giving the lowest mean for each model.
Full notes also give the lowest mean LOS error after SFT.
Task-aware selection reduces MAE relative to head--tail by 1.08--2.41 hours, but increases error relative to full notes by about 2.3 hours for Qwen and MedGemma; the Gemma difference is 0.07 hours and its interval includes zero.
Even so, no fine-tuned LOS model beats the constant predictor: all nine means lie between 55.15 and 60.38 hours, above its 54.97 hours, although the gap is within seed variation for the best configurations.
Adaptation therefore changes the relative value of input selection.
The zero-shot mortality advantage of relevance-based selection over positional truncation does not generalize across models after SFT (Fig.~\ref{fig:heatmap}), and once the models are trained on the task, retaining the full note gives the strongest mean performance across all three outcomes, although task-aware selection can still outperform head--tail in some settings.

\begin{table}[htp]
\caption{Mean end-to-end inference latency per admission for the 4B SFT models, averaged over models (6,553 validation admissions).}\label{tab:timing}
\centering\footnotesize
\setlength{\tabcolsep}{3pt}
\begin{tabular}{@{}lrrrrr@{}}
\toprule
 & & Retained & \multicolumn{3}{c}{Seconds per admission $\downarrow$} \\
\cmidrule(l){4-6}
Task & Budget & tokens & Full note & Head--tail & Ours \\
\midrule
Mortality & 1,024 & 1,014 & 0.230 & \textbf{0.173} & 1.626 \\
Readmission & 256 & 255 & 0.228 & \textbf{0.167} & 0.187 \\
LOS & 512 & 511 & 0.138 & \textbf{0.108} & 0.141 \\
\bottomrule
\end{tabular}
\end{table}

\subsection{RQ3: Does Context Reduction Notes Improve End-to-End Inference Efficiency?}

Table~\ref{tab:timing} reports retained note tokens and mean inference time for each task.
Before compression, the three 4B models see about 2,736 note tokens per validation admission, averaged over their tokenizers.
Task-aware input retains about 1,014 tokens for mortality, 255 for readmission and 511 for LOS, reductions of approximately 63\%, 91\% and 81\%; head--tail retains the same number to within one token.
Head--tail truncation is the fastest policy for every task.
Lexical selection is faster than full-note processing for readmission and roughly as fast for LOS, whereas the semantic selection used for mortality makes it about seven times slower than the full note (1.626 versus 0.230 seconds per admission).

\begin{figure*}[t]
\centering
\includegraphics[width=\textwidth]{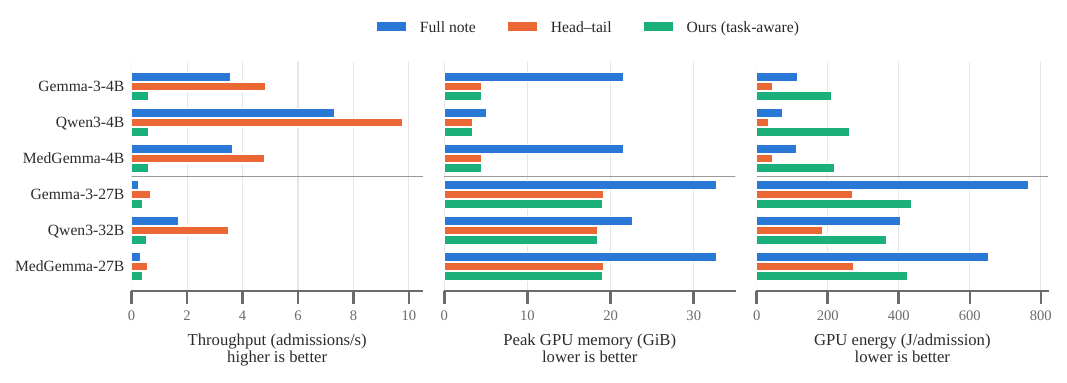}
\caption{End-to-end mortality inference cost across model and input configurations on one H100 (6,553 validation admissions, batch size one). Head--tail and Ours use a 1,024-token budget, and all values include input preparation and selection.}
\label{fig:cost}
\end{figure*}

Fig.~\ref{fig:cost} separates the effects of compression on throughput, peak GPU memory and GPU energy for mortality, with head--tail and task-aware selection using a 1,024-token budget.
For the 4B models, both compressed policies reduce peak memory: Qwen3-4B falls from 5.13 to 3.40 GiB, and Gemma-3-4B-IT and MedGemma-4B-IT fall from 21.59 to 4.54 GiB; the high full-note figure for the 4B Gemma models likely also reflects the uncompiled FlexAttention required to reproduce their saved predictions.
Head--tail also increases throughput from 3.58--7.31 to 4.78--9.76 admissions/s and more than halves GPU energy.
In contrast, task-aware selection reaches only 0.61--0.62 admissions/s and increases energy from 73.29--113.80 to 211.52--260.15 J/admission, consistent with the GPU drawing idle power while the CPU embeds sentences.
For these models, the cost of semantic sentence selection outweighs the savings from processing fewer tokens.
The two 27B Gemma models behave differently because their full-note inference is particularly expensive.
For Gemma-3-27B-IT, task-aware selection reduces peak memory from 32.75 to 19.10 GiB, increases throughput from 0.24 to 0.38 admissions/s, and reduces GPU energy from 766.58 to 435.04 J/admission.
MedGemma-27B-IT shows the same pattern: memory falls from 32.75 to 19.10 GiB, throughput rises from 0.31 to 0.39 admissions/s, and energy falls from 653.95 to 424.29 J/admission.
Qwen3-32B, the largest model, does not show this net gain: task-aware selection reduces memory from 22.62 to 18.48 GiB and energy from 405.21 to 366.14 J/admission, but throughput falls from 1.68 to 0.55 admissions/s.
The benefit for the 27B Gemma models is therefore not a general consequence of scale; their high full-note cost may partly reflect the attention implementation, as for the 4B Gemma models.
Head--tail remains the most efficient policy for all three large models, giving both the highest throughput and the lowest measured energy.

RQ3 therefore separates three benefits that need not coincide: fewer input tokens, lower peak memory, and faster or lower-energy inference.
Across model families, Qwen exhibits lower peak memory than Gemma/MedGemma under the same input policies, with the difference being particularly large for full-note inference. 
This difference may reflects their varying model architecture and runtime implementation.
Compression consistently reduces the token count and peak memory, but its effect on throughput and energy depends on the balance between selector overhead and the cost of the language-model forward pass.
For the 4B models and Qwen3-32B, semantic selection costs more time than it saves; only for the two 27B Gemma models, whose full-note inference is most expensive, does it yield a net throughput and energy benefit relative to full-note inference.
Retained token count alone therefore does not reliably characterize end-to-end efficiency.

\subsection{RQ4: Can Small Models Remain Competitive with Larger Models?}

To isolate model scale on test, we compare Qwen3-4B and Qwen3-32B after SFT on the same admissions, using matched input policies and the same 512-label, three-seed protocol (Tables~\ref{tab:performance} and~\ref{tab:scale_validation}).
The larger model is not consistently better.
Qwen3-32B has higher mortality AUPRC under all three inputs (0.984, 0.973 and 0.972 versus 0.980, 0.964 and 0.969 for full note, head--tail and Ours).
Readmission is mixed: Qwen3-4B is higher with the full note (0.238 versus 0.236) and head--tail (0.212 versus 0.211), while Qwen3-32B is higher with Ours (0.204 versus 0.197).
Qwen3-4B has the lower LOS MAE under all three inputs (55.15, 59.53 and 57.47 versus 57.10, 59.65 and 57.75 hours).
Increasing Qwen model size therefore yields a small mortality gain but does not consistently improve readmission or LOS under the fixed adaptation protocol.

\begin{table}[htp]
\caption{Test performance of the larger counterparts of the 4B models on the same 6,558 admissions. M: mortality, R: readmission; metrics and settings as in Table~\ref{tab:performance}.}
\label{tab:scale_validation}\label{tab:scale}
\centering\footnotesize
\setlength{\tabcolsep}{3pt}
\begin{tabular}{@{}llrrr@{}}
\toprule
Model & Input & M $\uparrow$ & R $\uparrow$ & LOS $\downarrow$ \\
\midrule
\multicolumn{5}{l}{\textit{Zero-shot}} \\
Gemma-3-27B-IT & Full note & 0.834 & 0.212 & 54.37 \\
 & Head--tail & 0.804 & 0.210 & 72.03 \\
 & Ours & 0.863 & 0.202 & 64.90 \\
\addlinespace[2pt]
Qwen3-32B & Full note & 0.835 & 0.211 & 54.04 \\
 & Head--tail & 0.764 & 0.224 & 66.24 \\
 & Ours & 0.849 & 0.208 & 62.28 \\
\addlinespace[2pt]
MedGemma-27B-IT & Full note & 0.844 & 0.202 & 51.97 \\
 & Head--tail & 0.785 & 0.209 & 64.55 \\
 & Ours & 0.862 & 0.199 & 60.03 \\
\midrule
\multicolumn{5}{l}{\textit{SFT}} \\
Gemma-3-27B-IT & Full note & 0.982 & 0.236 & 62.92 \\
 & Head--tail & 0.977 & 0.216 & 61.71 \\
 & Ours & 0.972 & 0.219 & 78.64 \\
\addlinespace[2pt]
Qwen3-32B & Full note & 0.984 & 0.236 & 57.10 \\
 & Head--tail & 0.973 & 0.211 & 59.65 \\
 & Ours & 0.972 & 0.204 & 57.75 \\
\addlinespace[2pt]
MedGemma-27B-IT & Full note & 0.980 & 0.213 & 59.57 \\
 & Head--tail & 0.972 & 0.217 & 54.53 \\
 & Ours & 0.916 & 0.221 & 70.49 \\
\bottomrule
\end{tabular}
\end{table}

Table~\ref{tab:scale_validation} reports Gemma-3-27B-IT and MedGemma-27B-IT on the same test admissions to compare with SLMs.
The Gemma families show a consistent pattern: after SFT, the 27B models match their 4B counterparts on full-note mortality (0.982 versus 0.982 and 0.980 versus 0.981) but have higher full-note LOS error (62.92 versus 57.73 and 59.57 versus 55.67 hours).
Among the large models after SFT, full notes give the highest mortality AUPRC for all three (0.984 for Qwen3-32B, 0.982 for Gemma-3-27B-IT and 0.980 for MedGemma-27B-IT), and task-aware selection is lower in each case, dropping to 0.916 for MedGemma.
Readmission is less consistent: full notes are best for Qwen and Gemma, whereas MedGemma obtains its highest AUPRC with task-aware input (0.221 versus 0.217 for head--tail and 0.213 for the full note).
LOS shows no uniform preference: full notes are best for Qwen (57.10 hours) and head--tail for Gemma (61.71 hours) and MedGemma (54.53 hours), while task-aware selection has the highest error for both 27B Gemma models.
MedGemma-27B-IT with head--tail input is the only fine-tuned configuration whose LOS MAE falls below the 54.97-hour constant baseline, by 0.44 hours.

These results do not support a simple relationship in which increasing model size or supplying selected context consistently improves performance.
The 32B Qwen model improves mortality modestly, but the 4B model remains competitive and is better on LOS under every matched input policy.
Moreover, selected context is not what makes the smaller model competitive: after SFT, the full note is the strongest input for both Qwen sizes on mortality and readmission, and the large-model results show no systematic advantage for task-aware selection.

\section{Discussion}\label{discussion}

\paragraph{Clinical context allocation should be treated as a system configuration rather than a fixed preprocessing rule}
Our results show that the appropriate amount and type of clinical context depends on both the target workload and the model adaptation setting.
For zero-shot mortality estimation, task-aware selection consistently improves over position-based head--tail truncation across the evaluated 4B models, indicating that allocating a limited token budget to clinically relevant evidence can be preferable to retaining text based only on document position.
The same policy is less effective for readmission and LOS, and full-note input becomes the strongest accuracy-oriented configuration after supervised fine-tuning.
These differences suggest that a clinical inference system should not apply one universal compression policy across all workloads.
Instead, the context policy should be selected jointly with the outcome task, model, and available resource budget.
In a deployed system, this creates a configurable operating point: full context can be used when predictive performance is the primary objective, whereas targeted or position-based compression can be used when memory or inference budgets are more restrictive.

\paragraph{End-to-end pipeline cost, rather than token reduction alone, determines whether context compression is useful}
The systems measurements show that reducing the number of SLM input tokens consistently lowers peak inference memory, but does not necessarily improve latency or energy consumption.
Head--tail truncation introduces negligible preprocessing overhead and consequently provides the highest throughput and lowest measured GPU energy in our experiments.
Lightweight lexical selection also remains competitive with full-note processing for readmission and LOS.
In contrast, semantic sentence scoring for mortality makes the complete pipeline slower than full-note inference for the 4B models and Qwen3-32B, and more energy-intensive for the 4B models; it yields a net gain only for the two 27B Gemma models, whose full-note inference is particularly expensive.
This result highlights an important distinction between \emph{model-level} and \emph{system-level} efficiency: an input policy is beneficial only when the resources saved during SLM execution exceed the resources required to construct that input.
Efficient clinical systems should therefore account explicitly for preprocessing, retrieval, memory, and prediction costs rather than using retained token count as a proxy for deployment efficiency.
A promising future direction is adaptive selection, in which inexpensive processing is used for most cases and more costly evidence retrieval is invoked only when the expected predictive benefit justifies the additional system cost.

\paragraph{Right-sizing the model can provide a better deployment trade-off than parameter scaling}
The model-scale experiments further suggest that larger language models are not automatically the best system choice for clinical outcome workloads.
Under matched supervision and input policies, Qwen3-32B provides only a small mortality improvement over Qwen3-4B, while the 4B model remains comparable for readmission and achieves lower LOS error across the evaluated inputs.
These modest and task-dependent performance differences contrast with the substantially larger memory, latency, and energy requirements observed for the larger models.
The practical implication is not that compact models universally replace large clinical language models, but that model size should be selected according to the marginal predictive value obtained per unit of system resource.
For resource-constrained health platforms, our results favor architectures that combine a compact, task-adapted SLM with an appropriate context policy before resorting to model scaling.
This also motivates future mobile and edge systems that dynamically allocate both model capacity and clinical context according to case difficulty, available memory, latency requirements, and energy state.

\section{Related Work}\label{related}

\paragraph{Language Models for Outcome Prediction} ClinicalBERT adapted BERT to clinical notes and evaluated 30-day readmission using discharge summaries and notes from the first days of ICU care in MIMIC-III~\cite{huang2019clinicalbert}.
Because BERT reads at most 512 tokens, ClinicalBERT split long notes into subsequences and combined their predictions.
NYUTron pretrained a 109-million-parameter encoder on 7.25 million notes from 387,144 patients and adapted it to five clinical and operational outcomes, including readmission, mortality and LOS~\cite{jiang2023nyutron}.
Its prospective readmission evaluation also demonstrated integration with an electronic health record.
GatorTron studied how scaling clinical pretraining affected language-understanding tasks~\cite{yang2022gatortron}, while ClinicRealm compared language models with conventional predictors on non-generative clinical prediction tasks~\cite{zhu2026clinicrealm}.
Across those studies, the handling of long clinical notes was generally treated as part of model implementation, for example through segmentation, truncation, or expanded context windows, rather than as the primary experimental variable.
Consequently, less is known about how the choice of clinical context itself affects outcome prediction, particularly when the prediction model is small.
Our work addresses this gap by treating the input policy as an explicit experimental factor and comparing complete notes, positional truncation, and relevance-based selection across multiple outcome tasks and model adaptation settings.
We further examine whether the effect of context selection changes with model scale.

\paragraph{Inference Efficiency in Health Informatics} Prior work on efficient clinical models has primarily focused on reducing model size or accelerating model execution.
NYUTron converted its fitted model into an accelerated inference format for integration with the clinical workflow~\cite{jiang2023nyutron}.
MedMobile adapted a 3.8B-parameter Phi-3 model for medical question answering, motivating compact models for mobile-oriented applications~\cite{vishwanath2025medmobile}.
MediPhi developed 3.8B clinical models through domain adaptation, model merging and alignment~\cite{corbeil2025mediphi}.
Long-document models such as Clinical-Longformer and Clinical-BigBird instead expanded the amount of clinical text that a model can process directly~\cite{li2022clinicallongformer}.
These approaches primarily change the prediction model or its context capacity, rather than determining which portions of a long note are worth processing for a particular outcome.
Input compression has addressed this problem more directly in general-domain language tasks.
Selective Context removes low-information text, while LLMLingua and its successors shorten prompts using learned or relevance-conditioned scoring~\cite{li2023selective,jiang2023llmlingua,jiang2024longllmlingua,pan2024llmlingua2}.
These methods were developed and evaluated on general-domain benchmarks such as question answering, reasoning and summarization, where relevant evidence may differ from the distributed clinical information contained in a discharge summary.
Clinical outcome analysis therefore presents a distinct efficiency problem.
Reducing the input may lower inference cost, but aggressive selection may also remove evidence needed for prediction, while the selection process itself introduces additional overhead.
We evaluate this trade-off at the pipeline level by considering both outcome performance and system efficiency, including retained input, throughput, peak inference memory, GPU energy consumption, and the time required for context selection.

\section{Conclusion}\label{conclusion}

We studied the design of resource-efficient SLM inference pipelines for retrospective clinical outcome analysis from discharge summaries, focusing on the interaction among context allocation, model adaptation, and model scale. 
Our task-aware selection improves zero-shot mortality estimation over position-based truncation and consistently outperforms random selection on the validation tasks, whereas supervised fine-tuning generally favors retaining the full note, indicating that the optimal context policy depends on both the workload and adaptation regime. 
From a systems perspective, context compression consistently reduces peak inference memory, but its effects on throughput and GPU energy depend on the cost of obtaining the compressed context: lightweight truncation provides the strongest efficiency gains, while semantic selection is beneficial only when its additional processing cost is outweighed by savings in the language-model forward pass. 
Model scaling likewise provides limited and task-dependent returns, with Qwen3-4B remaining competitive with Qwen3-32B after supervised adaptation despite substantially lower resource requirements. 
Our results indicate that efficient clinical AI systems should jointly optimize model capacity, context allocation, and selection overhead rather than treating parameter count or retained tokens as isolated measures of efficiency. 
This systems perspective provides a foundation for future mobile and edge health platforms that dynamically allocate clinical context and computation according to task requirements, resource availability, and case difficulty.

\paragraph{Limitations and Future Work} This study deliberately uses a controlled design to isolate how context allocation, model adaptation, and inference cost interact in SLM-based clinical analysis. The task-aware selector therefore relies on predefined clinical vocabularies and validation-selected budgets, while supervised adaptation uses a fixed 512-label regime and the in-context setting uses compact demonstrations; these choices reduce experimental confounding and make the efficiency comparisons reproducible, although broader supervision regimes and learned selectors may reveal additional operating points. Likewise, our H100 measurements provide a consistent platform for comparing throughput, memory, and GPU energy across models and input policies while accounting for selection overhead, but they do not yet capture device-specific factors such as mobile battery use, thermal behavior, or CPU energy. The current results should thus be interpreted primarily as a controlled systems study of the accuracy--resource trade-off rather than as a final mobile deployment benchmark. In future work, we will extend this framework with adaptive evidence selection that invokes more expensive processing only when necessary, evaluate additional note types and longitudinal clinical records across external health systems, and validate the resulting design principles through end-to-end measurements on mobile and edge hardware.

\section*{Acknowledgment}
The authors thank anonymous reviewers for their insightful feedback. 
The project was partially supported by the National Science Foundation (NSF) under awards HCC-2502941 and III-2646189.
We thank the computing resources by iTiger GPU cluster~\cite{sharif2026cultivating} supported by the NSF MRI award 2318210.

\bibliographystyle{IEEEtran}
\bibliography{ichi27}

\end{document}